\pdfoutput=1

\documentclass[11pt]{article}
\usepackage[T1]{fontenc}
\usepackage{lmodern}
\usepackage[english]{babel}
\usepackage[margin=1in]{geometry}
\usepackage{amsmath}
\usepackage{xcolor}
\usepackage{booktabs}
\usepackage{tabularx}
\usepackage{array}
\usepackage{authblk}
\usepackage{setspace}
\usepackage[hidelinks]{hyperref}
\usepackage{apacite} 
\hypersetup{pdftitle={Where Coders Disagree},pdfauthor={Zewei (Victor) Tian, Michael Xiao, Alex Liu, Min Sun}}

\newcolumntype{Y}{>{\raggedright\arraybackslash}X}

\title{Where Coders Disagree: Locating the Active--Constructive Boundary in the Requested Cognitive Demand of AI Writing Feedback}
\author[1]{Zewei (Victor) Tian}
\author[1]{Michael Xiao}
\author[2]{Alex Liu}
\author[1,2]{Min Sun}
\affil[1]{College of Education, University of Washington}
\affil[2]{Colleague AI}
\date{Preprint, December 2026}

\begin{document}

\maketitle

\begingroup
\renewcommand{\thefootnote}{}
\footnotetext{Preprint of an article accepted for publication in the \textit{Journal of Learning Analytics} (LAK27 Research Track). This version has not been typeset by the publisher.}
\endgroup

\begin{abstract}
\noindent AI tools increasingly write formative feedback for K--12 students, but little is known about how reliably such feedback can be coded for the cognitive demand it requests. We adapted the ICAP framework into a rubric for requested cognitive demand and applied it to 500 AI-generated feedback messages on public grade 6--12 essays (PERSUADE 2.0). Every message ended with a request, so coding was in practice a choice between Active and Constructive. Two human coders, who saw the feedback but not the essays, agreed moderately ($\kappa = 0.48$, 95\% CI 0.33--0.63). Of 27 disagreements, 25 separated Active from Constructive. Most concerned requests to add or develop examples, typically on tasks without source texts. For such requests the rubric decides by the wording, whereas ICAP's distinction turns on whether the requested content is given or generated. Three language models from one vendor were more often split on the disputed items (11/27) than on the agreed items (9/73), but their disagreement missed most disputes. We discuss implications for rubric design and for auditing AI feedback.

\vspace{0.5em}
\end{abstract}

\section*{Notes for Practice}
\begin{itemize}
  \item Large language models increasingly draft feedback on student writing, and the ICAP framework offers categories for the cognitive work that a learning activity asks of students.
  \item Human coders and language models disagreed mainly on whether requests to add, develop, or ``explain'' examples ask for Active or Constructive work. Under ICAP, the answer depends on whether the student can take the example from a source or must invent it.
  \item Disagreement among three AI coders was more common on the items humans disputed. It could serve as a low-cost flag for routing feedback to human review, although in this study it missed more than half of the disputed items.
  \item When explanation is the goal, feedback can ask for it explicitly and separately from a request to add material. Studies that code feedback can report where coders disagree, not only an overall agreement coefficient.
\end{itemize}

\section{Introduction}
\label{sec:intro}

Large language models (LLMs) are increasingly used to draft feedback on student writing, and studies of such feedback have asked whether students perceive it as useful \cite{rudian2025} and whether educators judge it clear, specific, and helpful \cite{zhang2026}. A different property matters for how students engage with it: what the feedback asks the student to do next. ``Add a quotation from the article'' and ``Explain why this quotation supports your claim'' are both specific and both plausible, yet they request different kinds of work. The first asks the student to execute a change. The second asks the student to produce an explanation.

\citeA{hattie2007} identify ``Where to next?'' as one of the three questions effective feedback must answer. The ICAP framework \cite{chi2009,chiwylie2014} offers a vocabulary for the cognitive level of that next step, distinguishing Passive, Active, Constructive, and Interactive engagement. Coding AI-generated feedback with ICAP categories would let teachers, feedback designers, and platform auditors describe the demand a system places on students, and compare it with what they intend.

Any such description depends on a coding scheme that people can apply consistently. Reliability is usually summarized with a single coefficient, which hides where coders disagree. For a scheme that adapts an existing framework to a new kind of object, the location of disagreement is informative in its own right. It shows where the framework's categories fail to decide the case.

The question matters for learning analytics because indicators built on coded text inherit the ambiguities of the coding scheme. If requested cognitive demand is to be monitored across thousands of AI-generated messages, the codes will come from automated coders, and those coders must be checked against people \cite{pangakis2023}. A scheme that humans themselves apply inconsistently at a particular boundary will produce indicators that are least trustworthy exactly there. Knowing where that boundary lies tells analysts which part of an indicator needs human review and tells rubric designers which rule to clarify.

This paper asks one question: \textbf{Where do human coders and language models disagree when coding the requested cognitive demand of AI writing feedback, and what does that disagreement reveal about the rubric?} We answer it in three steps. We examine the structure of disagreement between two human coders, test whether disagreement among three LLM coders co-occurs with human disagreement, and read the disputed feedback against the rubric's rules.

The study makes three contributions. It locates a specific ambiguity in applying ICAP to feedback text, at the boundary between Active and Constructive for requests to add, develop, or ``explain'' examples, and traces much of it to a gap between the rubric's wording-based rules and ICAP's criterion of given versus generated content. It reports how closely disagreement among LLM coders tracks human disagreement: the two were associated, but model disagreement found only 11 of the 27 disputed items, so it can help prioritize human review but cannot replace it. It also demonstrates a privacy-preserving setup, built on public essays and generated feedback, that others can reuse to test revised rubrics.

\section{Background}
\label{sec:background}

\subsection{Feedback and What It Asks of the Student}

\citeA{hattie2007} describe effective feedback as answering three questions: ``Where am I going?'', ``How am I going?'', and ``Where to next?'' They also classify feedback by the level at which it operates: the task, the processing of the task, self-regulation, or the self. These levels describe what the feedback is about, not what its forward-looking component asks the student to do. Two next steps can address the same weakness at the same level of specificity while asking the student for different cognitive work. This study codes only the ``Where to next?'' component: the cognitive work the feedback asks the student to do next. Learning analytics work has treated feedback text as an object of measurement, from content analysis of written feedback \cite{cavalcanti2020} to learner-centred analytics of feedback content \cite{lin2023}. This study extends that line by asking whether the requested cognitive demand in feedback can be coded reliably.

\subsection{ICAP and the Requested Versus Enacted Distinction}

ICAP classifies learning activities by students' overt behavior \cite{chi2009,chiwylie2014}. Passive engagement involves receiving information. Active engagement involves manipulating given material, such as underlining or copying. Constructive engagement involves generating output that goes beyond the given information, such as explaining or drawing connections. Interactive engagement involves co-generating ideas with another person. The framework predicts that learning increases from Passive to Interactive.

A feedback request names an overt activity that the student is asked to perform: revise, add, explain, discuss. Because ICAP defines its modes by overt activity, its categories can be applied to the activity a request describes. This application requires a clear boundary, however. \citeA{chi2018}, translating ICAP into classroom instruction, measured separately the modes teachers designed into lesson activities and the behaviors students enacted, treating alignment between the two as something to be measured rather than assumed. Our codes correspond to the designed side of that distinction. A ``Constructive'' code means that the feedback \textit{requests} generative activity. It does not mean that a student engaged constructively or that learning followed. We therefore use the term \textit{requested cognitive demand} throughout and make no claims about enacted engagement.

\subsection{LLMs as Coders}

LLMs are increasingly used to annotate text. ChatGPT exceeded crowd workers in accuracy and intercoder agreement on social-science annotation tasks \cite{gilardi2023}, but a replication across 27 tasks found performance highly contingent on dataset and task and concluded that LLM annotation must be validated against human labels \cite{pangakis2023}. In education research, LLMs have been used to develop qualitative codebooks, where hybrid human--LLM approaches yielded codebooks that coders could apply more reliably and human participation remained essential \cite{barany2024}. Closest to the present study, \citeA{liu2025} compared several GPT-4 coding approaches across constructs in the \textit{Journal of Learning Analytics}. No single approach performed best across constructs, and which one worked depended on characteristics of the construct. GPT-4 had particular difficulty with constructs that human coders also struggled to code reliably. Related work in human--computer interaction routes LLM labels that a verifier judges unreliable back to human annotators \cite{wang2024}, and LLMs have been evaluated as judges of educational content against expert ratings \cite{jaldi2026}.

Two points from this literature shape our design. First, agreement among LLMs, especially models from one vendor, is evidence about consistent coding behavior rather than about the validity of a construct. Second, if model difficulty tracks human difficulty \cite{liu2025}, disagreement among models may indicate where a coding scheme is ambiguous. We test the second point directly.

\section{Method}
\label{sec:method}

\subsection{Essays and Feedback}

We drew essays from PERSUADE 2.0 \cite{crossley2024}, a public corpus of argumentative essays written by U.S.\ students in grades 6--12 in response to 15 prompts, covering independent and source-based (``text-dependent'') writing tasks. From the 15,594 essays in the publicly released training split, we excluded essays without a grade level or shorter than 50 words, then drew a sample of 500 stratified by grade level and task type. The sample contained essays from grades 6 ($n = 57$), 8 ($n = 129$), 9 ($n = 75$), 10 ($n = 123$), 11 ($n = 60$), and 12 ($n = 56$)\footnote{The public training split of PERSUADE 2.0 contains no grade 7 essays. Grade and task type are partly confounded in the corpus: all grade 6 essays are text-dependent, and all grade 11 and 12 essays are independent.}, with 256 independent and 244 text-dependent essays.

For each essay, \texttt{claude-haiku-4-5} generated one feedback message in the ``Two Stars and a Wish'' format, a classroom feedback structure consisting of two specific strengths followed by one request for improvement. We chose this format because the rubric anticipates it (Section~\ref{sec:rubric}) and because it gives every message one clearly delimited forward-looking part, the Wish, which is the part the rubric codes. A single Wish can still combine several requests. The prompt instructed the model to write as an experienced middle and high school English teacher, to ground every point in the essay and assignment prompt, and to keep the feedback concise and grade-appropriate. The sample therefore contains no request-free feedback by design. The format also conditions the ICAP distribution. Because every message ends with a Wish, Passive codes are structurally absent, and Interactive codes can arise only when the single Wish asks for dialogue. The observed distribution therefore estimates requested demand under a one-request format, not under unconstrained feedback.

\subsection{Coding Scheme}
\label{sec:rubric}

We derived the rubric (version 3.0, internally titled ``Feedback Demand Level'') from ICAP and refined it in pilot work. It codes the highest ICAP mode that a feedback message asks the student to perform in order to act on it. Because ICAP classifies activities by overt behavior \cite{chiwylie2014}, coders ignore evaluative content such as praise and scores, which requests no activity, and code only the forward-looking request, the ``Where to next?'' part of feedback \cite{hattie2007}. Each code then corresponds to one ICAP mode, defined by the activity the request names (Table~\ref{tab:rubric}). Because ICAP orders the modes from Passive to Interactive, a request that names activities at more than one level is coded at the highest (``highest level wins''). The rubric also lists what it does not measure, including the quality of the student's work, the level the student demonstrated, and the demand of the assignment.

\begin{table}[htb]
\caption{Rubric codes, the ICAP mode each operationalizes, and examples from the rubric.}
\label{tab:rubric}
\footnotesize
\begin{tabularx}{\linewidth}{@{}p{0.7cm}>{\raggedright\arraybackslash}p{3.4cm}YY@{}}
\toprule
Code & ICAP mode (defining activity) & A request receives the code when it\ldots & Example from the rubric \\
\midrule
P & Passive (receiving information) & names no activity; the message only evaluates or points to a gap & ``Your reflection paragraph is missing.'' \\
A & Active (manipulating given material) & asks for an action the student can execute without generating new understanding, such as revising or adding material & ``Add a conclusion paragraph summarizing your key findings.'' \\
C & Constructive (generating output beyond the given information) & requires explaining, reflecting, predicting, connecting, or analyzing & ``Explain why diversification affected your returns the way it did\ldots'' \\
I & Interactive (co-generating ideas with another person) & requires dialogue with a teacher or peer & ``Discuss with your teacher why your hypothesis was or wasn't supported\ldots'' \\
\bottomrule
\multicolumn{4}{@{}p{\linewidth}@{}}{\textit{Note.} U (Uncodable) is reserved for empty, non-English, or system-generated text.}
\end{tabularx}
\end{table}

Decision rules settle recurring cases, including ``add X or include X $\rightarrow$ A,'' ``a request that asks why or how $\rightarrow$ C,'' and ``Consider X: code by the object of X.'' The rubric's worked example applies ``highest level wins'' to a request that combines an addition with an explanation and codes it C. Linguistic signals support the rules, such as imperative verbs for A and interrogative sentences for C. The rubric's examples for A all involve specified or available material, such as quotations or numbers from the student's own calculations; none asks the student to invent content.

Version 3.0 came out of pilot work on AI-generated feedback from a K--12 grading tool, in which two LLM-simulated coders, prompted to take a conservative and a constructivist reading, coded the same messages with an earlier version. The simulated coders had coded different objects, one the feedback and the other the underlying assignment, so version 3.0 specifies that only the feedback is coded and reserves P for messages without a request. Feedback formats labeled the request differently, or not at all, so version 3.0 says where to find the request in each common format, including Stars and Wishes. Most disagreements fell at the A/C boundary, often on requests such as ``Consider expanding on why\ldots,'' which version 3.0 codes by the object of ``Consider.'' The rubric was fixed before the present study. We do not report the pilot data, which concern real students.

Because every message contains a request, coding was in practice a choice between A and C: no coder assigned P, and I was assigned to at most 6 of the 500 items by any model and to 2 of the 100 human-coded items by one coder.

\subsection{Human Coding}

Two coders independently coded a subsample of 100 items drawn from the 500, stratified by grade level and task type and not filtered by any model label (grade 6, $n = 11$; grade 8, $n = 23$; grade 9, $n = 22$; grade 10, $n = 22$; grade 11, $n = 11$; grade 12, $n = 11$; 56 independent and 44 text-dependent items). In a purpose-built browser interface, coders saw the grade level, task type, prompt name, and full feedback message for each item, but never the essay, the source texts, or any model label. They therefore knew whether a task supplied source texts, but not what the essay or the sources contained. Both coders saw the items in the same random order, fixed in advance, and could return to earlier items. Coders assigned a level, a confidence rating from 1 (low) to 3 (high), and optional notes.

One coder was the author, and the other was a research assistant.

\subsection{Model and Rule-Based Coding}

Three models from one vendor, \texttt{claude-haiku-4-5}, \texttt{claude-sonnet-5}, and \texttt{claude-opus-5}, coded all 500 items. Each received the full rubric as a system prompt and the full feedback message, and returned a level, a confidence rating, and a one-sentence rationale in JSON. Models ran with their default settings, and each item was coded once per model. Outputs that failed to parse because they exceeded the response length limit were re-run with a larger limit, so that every item has a valid label from every model.

We also implemented a deterministic rule-based classifier. It extracts the Wish with a regular expression on the template's bold ``Wish:'' label, which matched all 500 messages, and applies the rubric's listed linguistic signals as keyword patterns with a fixed precedence (I, then C, then A, then P). It serves as a transparent reference for how far surface cues alone reproduce the codes.

These sources are not independent of one another, and we treat them as comparisons of coding behavior rather than as validations. The three models share a vendor, the model that generated the feedback is also one of the coders, and the rule-based classifier is derived from the same rubric the other coders used.

\subsection{Analysis}

We computed Cohen's $\kappa$ between the two human coders, with a 95\% percentile bootstrap confidence interval from 5,000 resamples of items, and examined the confusion matrix and the direction of disagreements. To test whether model disagreement co-occurs with human disagreement, we classified each of the 100 items by whether the humans agreed and whether the three models were unanimous, and applied Fisher's exact test to the resulting $2 \times 2$ table. We treat this test as exploratory. None of the analyses were preregistered. The A/C boundary had been the main source of disagreement in pilot work (Section~\ref{sec:rubric}), but we stated no hypothesis about it in advance. We examined it because the human confusion matrix pointed to it, and we specified the test of co-occurrence after the human codes were collected. For the odds ratio we report the conditional maximum-likelihood estimate with its exact 95\% confidence interval, and we describe the flag by its sensitivity and precision with Wilson intervals. We report Cohen's $\kappa$ between each human coder and each other labeler as a description of coding behavior. Finally, we read all disputed items alongside the rubric to identify recurring request forms and the rules that bear on them. We did not adjudicate disagreements, and we report both readings where they arise.

\section{Results}
\label{sec:results}

\subsection{Human Agreement and the Structure of Disagreement}

The two coders agreed on 73 of 100 items (Cohen's $\kappa = 0.479$, 95\% CI [0.331, 0.630]). The rubric's own interpretation scale labels this level moderate, and it falls below the minimum of $\kappa = 0.61$ that the rubric sets for use.

Table~\ref{tab:confusion} shows that disagreement was concentrated on a single boundary. Twenty-five of the 27 disagreements separated A from C. Twenty-three of those went in one direction (Coder 1 A, Coder 2 C) and two in the other (exact McNemar $p < .001$), so the coders differed systematically in how readily they assigned C: Coder 1 assigned C to 30 items and Coder 2 to 51. The remaining two disagreements separated A from I.

\begin{table}[htb]
\caption{Confusion matrix for the two human coders ($n = 100$).}
\label{tab:confusion}
\centering
\begin{tabular}{lrrrr}
\toprule
Coder 1 $\backslash$ Coder 2 & A & C & I & Total \\
\midrule
A & 45 & 23 & 2 & 70 \\
C & 2 & 28 & 0 & 30 \\
\midrule
Total & 47 & 51 & 2 & 100 \\
\bottomrule
\end{tabular}
\end{table}

Most dominant-direction disputes came from independent tasks, which supply no source texts: 17 of the 23 came from the 56 independent items and 6 from the 44 text-dependent items (Fisher's exact $p = .058$). Among independent-task Wishes that mentioned an example or scenario ($n = 23$), Coder 1 assigned C to 3 and Coder 2 to 16. Such Wishes were far more common on independent tasks (132 of 256 messages vs.\ 42 of 244), and task type is confounded with prompt and grade, so these counts cannot separate a request's wording from the availability of source material.

The coders' confidence ratings did not mark the disputed items. Coder 1's mean confidence was 2.85 on disputed items and 2.68 on agreed items, and Coder 2's was 2.78 and 2.88. Both coders gave the highest rating on 17 of the 27 disputed items, a share similar to that on agreed items (43 of 73), and neither gave the lowest rating to any disputed item. The coders disagreed confidently.

\subsection{What the Disputed Requests Look Like}

The 23 items in the dominant direction take four forms. Eleven ask the student to supply an example or scenario of their own, all on independent tasks, and many phrase the request as a question, such as ``Can you give a specific example of\ldots?'' Seven attach an explicit clause asking the student to explain how the evidence supports the claim or to answer a counterargument. Three ask for details from a source text but phrase the request in explanatory terms, such as ``explain'' or ``how.'' Two ask the student to take a clearer position. All three models assigned C to the seven items with an explanation clause. Only Coder 2 recorded notes on these 23 items, and nearly all frame the request as requiring the student to ``explain'' or ``generate'' something.

Table~\ref{tab:examples} presents one item from each of the three largest forms, with the rubric text that supports each reading.

\begin{table}[htb]
\caption{Representative disputed requests with the rubric basis for each reading.}
\label{tab:examples}
\footnotesize
\begin{tabularx}{\linewidth}{@{}p{0.9cm}YYY>{\raggedright\arraybackslash}p{2.3cm}@{}}
\toprule
Item & Request (excerpt) & Basis for A & Basis for C & Model and rule labels \\
\midrule
H045 & ``\ldots adding specific examples or evidence to support your claims. For instance, \ldots\ can you give a specific example of how a student might be distracted\ldots?'' & ``Add X $\rightarrow$ A.'' The question asks for an example to add. & Interrogatives are a listed C signal. Coder 2: ``must generate specific examples that explain how the claims would work in real situations.'' & haiku C, sonnet C, opus A; rule C \\
\addlinespace
H041 & ``\ldots pull out specific facts, statistics, or quotes from your sources\ldots\ and explain how each piece of evidence supports your point.'' & ``Include X $\rightarrow$ A,'' if the explanation clause is read as part of the directive to include evidence. & Explicit explanation clause. ``Highest level wins $\rightarrow$ C,'' as in the rubric's worked example. & haiku C, sonnet C, opus C; rule C \\
\addlinespace
H080 & ``\ldots include more specific details from [the article] to support your claim\ldots\ (for example, explain what scientists discovered when they took clearer pictures\ldots)'' & ``Explain'' here asks for content reported from the article. & ``Explain'' is a listed C signal. Coder 2 read the request as explaining how the details support the claim. & haiku C, sonnet A, opus A; rule C \\
\bottomrule
\multicolumn{5}{@{}p{\linewidth}@{}}{\textit{Note.} In all three items, Coder 1 assigned A and Coder 2 assigned C.}
\end{tabularx}
\end{table}

\subsection{Model Disagreement and Human Disagreement}

Model disagreement was associated with human disagreement. The three models were not unanimous on 11 of the 27 items the humans disputed, compared with 9 of the 73 items the humans agreed on (odds ratio $= 4.79$, exact 95\% CI [1.52, 15.7]; Fisher's exact $p = .004$). The association is incomplete, however. The models were unanimous on the remaining 16 disputed items, as with H041 in Table~\ref{tab:examples}, where all three assigned C. Most of this signal came from one model. On 16 of the 20 non-unanimous items, haiku differed from sonnet and opus, which agreed with each other. In effect, the three models show two coding behaviors, and one of them belongs to the model that generated the feedback.

On the 23 items in the dominant direction, the models divided along the same line as the humans: haiku assigned C to 17, sonnet to 9, and opus to 8, and the rule-based classifier assigned C to 20.

Table~\ref{tab:humanmodel} reports agreement between each human coder and each other labeler. Sonnet's and opus's agreement with each coder was at least as high as the coders' agreement with each other, and haiku agreed more closely with Coder 2 than with Coder 1. With 100 items and a wide interval around the human--human coefficient, these differences describe coding behavior, not evidence that the models match trained coders.

\begin{table}[htb]
\caption{Cohen's $\kappa$ between each human coder and each other labeler ($n = 100$).}
\label{tab:humanmodel}
\centering
\begin{tabular}{lrrrr}
\toprule
 & \texttt{claude-haiku-4-5} & \texttt{claude-sonnet-5} & \texttt{claude-opus-5} & Rule-based \\
\midrule
Coder 1 & 0.473 & 0.640 & 0.687 & 0.315 \\
Coder 2 & 0.646 & 0.593 & 0.635 & 0.522 \\
\bottomrule
\end{tabular}
\end{table}

\subsection{Context From the Full Model-Coded Sample}

Across all 500 items, the models' distributions showed the same asymmetry as the humans': haiku assigned 207 A, 290 C, and 3 I, sonnet 286 A, 212 C, and 2 I, and opus 272 A, 222 C, and 6 I. The three models agreed on 402 of 500 items (80.4\%), with Fleiss' $\kappa = 0.742$ and pairwise Cohen's $\kappa$ of 0.671 (haiku and sonnet), 0.679 (haiku and opus), and 0.888 (sonnet and opus). Given that the models share a vendor, this agreement indicates consistent coding behavior, not validity. The rule-based classifier agreed with haiku at $\kappa = 0.438$ and differed on 139 of 500 items. In 91 of these, the classifier assigned C where haiku assigned A, typically because ``why,'' ``how,'' or a question appeared inside a request to add material.

\section{Discussion}
\label{sec:discussion}

\subsection{What the Disagreement Reveals About the Rubric}

The dominant-direction disputes differ in what the rubric says about them. For the seven requests with an explicit explanation or counterargument clause, the rubric is clear: its worked example codes an addition joined to an explanation as C, and all three models assigned C. These disputes look like a difference in how one coder applied the rule, perhaps in whether the clause counted as a separate demand. For requests to supply examples and to retrieve source details, the rubric's rules conflict. ``Add X'' is coded A, but questions and the words ``how'' and ``explain'' are C signals, and many of these requests contain both.

ICAP offers a way to settle these cases that the rubric does not use. It separates Active from Constructive by the relation between what the student produces and what the student is given: Active engagement manipulates given material, and Constructive engagement produces output that goes beyond it \cite{chiwylie2014}. By that criterion, the eleven requests to supply an example or scenario of the student's own would be Constructive, because the example must be generated, and the three requests to retrieve details from a source text would be Active, although they are phrased in explanatory terms. The rubric instead decides by the wording of the request, and its examples for A involve only specified or available material (Section~\ref{sec:rubric}). Coder 1's codes follow its rule ``add X $\rightarrow$ A'' in both groups. Coder 2's notes on nearly all of these items describe the request as asking the student to ``generate'' or ``explain'' something, which matches ICAP's criterion for the first group but not the second. The coders could not have applied ICAP's criterion fully in any case, because they saw the task type but not the essay or the sources. Much of the ambiguity we locate is therefore a product of the rubric. It lies between rules that code requests by their wording and a criterion that depends on where the requested content comes from.

The direction of disagreement (23 vs.\ 2) could reflect different coder thresholds as well as rubric ambiguity, and without adjudication or a third coder we cannot fully separate the two. The request forms suggest that both contribute: the explanation-clause disputes point to how a rule was applied, and the example and source-retrieval disputes point to rules that conflict. The confidence ratings add a further point. The coders disagreed without doubting their codes, which suggests that each applied a rule they took to be decisive. Under-specification of this kind does not show up when coders are asked where they are unsure. It appears only when their codes are compared item by item.

\citeA{liu2025} found that GPT-4 struggled most with constructs that human coders also found difficult, and our results point the same way at the level of items: model disagreement was more common on the items humans disputed, and the split between haiku and the other two models mirrored the split between the coders. The association was far from complete. Model disagreement caught 7 of the 14 disputes over examples and source details and none of the 7 explanation-clause disputes, where all three models applied the rubric's rule, so unanimous model labels do not show that an item is unambiguous for people.

A revised rubric could code requests to supply content by the source of that content: A when the student is to select it from the essay or a source text, and C when the student must generate it. It could also state that an explanation clause attached to an addition is a separate demand, as the worked example implies, and give coders the essay and the source texts so that they can apply these rules. Whether such rules would raise human agreement is an empirical question that this study does not answer.

The findings also bear on how coding schemes for learning analytics are validated when LLMs do most of the coding. Validation against human labels is necessary \cite{pangakis2023}, but a single agreement coefficient would have concealed the pattern reported here. The two coders' $\kappa$ of 0.479 describes a scheme whose disagreements fall almost entirely at one boundary. Reporting the confusion matrix and the text of disputed items turns an unsatisfying coefficient into a specific revision target. Likewise, a Fleiss' $\kappa$ of 0.742 among three models looks reassuring, yet it rests largely on two models that agreed closely with each other and with one of the two coders.

\subsection{Model Disagreement as a Review Signal, and Its Limits}

The association in Section~\ref{sec:results} suggests a possible use for model disagreement in practice. A teacher reviewing AI feedback before it reaches students, in the teacher-in-the-loop workflow that \citeA{zhang2026} recommend, could see which requests have an unclear cognitive demand and, if constructive work is intended, rewrite a request such as H045 to ask separately for an example and for an explanation of how it supports the claim. A feedback designer could revise prompt templates that repeatedly produce flagged requests, and an auditor sampling AI feedback could prioritize flagged items for human coding.

As a detector of human disagreement, the flag was weak. Flagging the 20 items on which the models disagreed would have sent one fifth of the feedback to review and surfaced 11 of the 27 disputes, a sensitivity of 41\% (95\% CI 25--59\%) and a precision of 55\% (34--74\%) against a base rate of 27\%. A random flag of the same size would be expected to surface about five disputes. The flag roughly doubles the yield of random sampling but misses most disputes, including all seven that the rubric's worked example settles, such as H041. Routing items to human review when automated labels look unreliable is not new \cite{wang2024}; this study adds evidence of how one such signal performs for this construct, where it can help prioritize review but cannot replace human coding. Because most flags reflect a split between haiku and the other two models, a flag built from other models, or from repeated runs of one model, might perform differently. We have not tested whether the flag changes teachers' or designers' decisions or affects students; evaluating it with teachers is the next step toward closing the loop with the people who would use it.

\subsection{Limitations}

The human evidence rests on two coders and 100 items. Agreement fell below the rubric's own threshold, and the interval around it is wide. Because we did not adjudicate disagreements, no set of reference labels exists, and all agreement statistics describe consistency rather than correctness. Coders did not see the essays or source texts, so they could not judge whether requested content was available to the student. The rubric replaced that judgment with rules about the wording of the request, and the location of disagreement partly reflects this design choice. The three models share a vendor, the model that generated the feedback also coded it, and each model coded each item once at default settings, so we cannot separate model differences from run-to-run variation. All feedback came from one generator and one prompt, in the Two Stars and a Wish format, for a single genre. The format guarantees one Wish per message, which is why the coding was in practice binary. Formats that can contain no request, or several separate ones, would bring Passive codes and multi-request coding into play. The disputes may also reflect this generator's habit of asking for examples, often as questions, and other generators may place disagreement elsewhere. The association between model and human disagreement is exploratory, was specified after the human codes were collected, and rests on 20 items on which the models disagreed.

\section{Conclusion}
\label{sec:conclusion}

Coding the requested cognitive demand of AI writing feedback with ICAP categories is feasible, but it is ambiguous at an identifiable boundary: whether requests to add, develop, or ``explain'' examples call for Active or Constructive work. In the feedback we studied, human disagreement concentrated at that boundary, especially where the student would have to supply the requested content. Disagreement among three language models was associated with it but missed most disputes. The finding gives rubric designers a specific target: code requests to supply content by where that content comes from, and give coders the materials needed to judge it. More generally, reporting where coders disagree, and not only how often, makes coding schemes easier to improve. Future work should recode the disputed items with the essays and sources visible, test explicit rules for the recurring request forms with new coders and new items, include other generators and models from other vendors, and examine with teachers whether an ambiguity flag improves how AI feedback is reviewed.



\section*{Declaration of Conflicting Interest}
The author is a researcher at a university research center that collaborates with Colleague AI, an education technology company spun off from the University of Washington that develops AI grading and feedback tools. The author holds no appointment with Colleague AI. 

\section*{Funding}
This work is supported by the Institute of Education Sciences of the U.S. Department of Education, through Grant R305C240012 and by several awards from the National Science Foundation (NSF \# 2043613, 2300291, 2405110) to the University of Washington, and a NSF SBIR/STTR award to Hensun Innovation LLC (\# 2423365). The opinions expressed are those of the author and do not represent views of the funders.

\section*{Ethics and Data Availability}
Essays come from PERSUADE 2.0, a publicly released, de-identified corpus distributed under a CC BY-NC-SA 4.0 license. The feedback was generated for this study and was not delivered to students, and no data were collected from students. 

\section*{Use of Generative AI}
\texttt{claude-haiku-4-5} generated the feedback analyzed in this study, and \texttt{claude-haiku-4-5}, \texttt{claude-sonnet-5}, and \texttt{claude-opus-5} served as coders, as described in Section~\ref{sec:method}. In pilot work, two LLM-simulated coders were used to test an earlier version of the rubric (Section~\ref{sec:rubric}). Generative AI was also used to assist with analysis scripting, and editing of this manuscript. The author reviewed all content and take responsibility for it. 

\bibliographystyle{apacite}
\bibliography{references}

\end{document}